\documentclass[conference]{IEEEtran}
\IEEEoverridecommandlockouts

\usepackage{cite}
\usepackage{amsmath,amssymb,amsfonts}
\usepackage{algorithmic}
\usepackage{graphicx}
\usepackage{textcomp}
\usepackage{xcolor}
\usepackage{float}
\usepackage{multirow}
\usepackage{rotating}
\usepackage{makecell}

\usepackage[utf8]{inputenc} 
\usepackage[T1]{fontenc}    
\usepackage[hidelinks]{hyperref}       
\usepackage{url}            
\usepackage{booktabs}       
\usepackage{amsfonts}       
\usepackage{nicefrac}       
\usepackage{microtype}      
\usepackage{xcolor}         
\usepackage{pgfplots}
\usepgfplotslibrary{fillbetween}
\usepackage{amsmath}
\pgfplotsset{compat=1.18}
\usepackage{csquotes}
\usepackage[most]{tcolorbox}
\usepackage{listings}
\lstdefinestyle{promptstyle}{
    basicstyle=\ttfamily\small,
    breaklines=true,
    breakatwhitespace=false,
    columns=fullflexible,
    keepspaces=true,
    showstringspaces=false,
    frame=none,
    upquote=true
}
\usepackage{upquote}

\usepackage{tcolorbox}
\tcbuselibrary{breakable}
\usepackage[caption=false,font=footnotesize]{subfig}

\usepackage{newtxtext}

\def\BibTeX{{\rm B\kern-.05em{\sc i\kern-.025em b}\kern-.08em
    T\kern-.1667em\lower.7ex\hbox{E}\kern-.125emX}}
\begin{document}

\newcommand{\Amin}[1]{\textcolor{red}{{\it [Amin: #1]}}}
\newcommand{\Brad}[1]{\textcolor{teal}{{\it [Brad: #1]}}}
\newcommand{\ChingTing}[1]{\textcolor{orange}{{\it [ChingTing: #1]}}}

\newcommand{\memgepa}[1]{MEM-GEPA}

\title{\memgepa{}: Experience-Driven Evolution of LLM-Based Agents through Mutation Memory}

\author{\IEEEauthorblockN{Amin Nikanjam, Ching-Ting Tsai, Bradley Rose, Soroosh Shahtalebi}
\IEEEauthorblockA{Huawei Canada, Toronto, Canada \\
\{amin.nikanjam1, bradley.rose, soroosh.shahtalebi\}@huawei.com, ching.ting.tsai@h-partners.com}
}

\maketitle

\begin{abstract}
Agents increasingly need to improve their behavior on complex tasks through repeated execution, evaluation, and adaptation. However, improvement attempts are often treated as individual steps, leaving limited persistent knowledge of which modifications were tried, why they were proposed, and what consequences they produced. We propose \memgepa{}, an experience-driven extension of GEPA that introduces a persistent Mutation Experience Memory (MEM) to record structured parent-child mutation experiences. Each experience captures the parent instruction, the reflection motivating the mutation, the resulting textual change, its outcome, and the observed objective changes. Relevant experiences are retrieved during subsequent reflection, enabling the optimization process to build on previous mutation attempts rather than treating each mutation as an isolated step. We evaluate \memgepa{} on four benchmarks and an interactive multi-step tool-using agent in NVIDIA NeMo Gym. In benchmarks, \memgepa{} achieves higher test scores than GEPA in several settings of models and tasks, although its benefits vary between models and tasks. In the interactive agent experiment, MEM-GEPA achieves a mean validation score of 86.67\%, compared with 82.78\% for GEPA, at their respective best-performing rollout checkpoints across three independent runs. These results suggest that persistent optimization experience can improve the evolution of LLM-based agents, while highlighting the dependence of its effectiveness on the underlying model and task.

\end{abstract}


\section{Introduction}

Large Language Model (LLM)-based agents increasingly operate in complex environments where they must reason over task context, use tools, interact with external systems, and adapt their behavior based on execution outcomes. As these systems become more capable and autonomous, improving their behavior cannot rely solely on manual prompt engineering, which is time-consuming and difficult to scale. Instead, agents require mechanisms that can support iterative improvement through repeated execution, evaluation, and adaptation. Reinforcement Learning (RL) approaches, such as Group Relative Policy Optimization (GRPO) \cite{shao2024deepseekmath}, rely on repeated interactions with the task environment to collect rollout data, making optimization computationally expensive, particularly when inference is performed through costly APIs \cite{chen2026stepwise, wang2025actingreasoning}. This motivates approaches that treat agent improvement as an optimization process in which execution experience can be used to modify the natural-language components that govern agent behavior \cite{agrawal2025gepa, agrawal2024mipro}.

Recent methods have explored automated optimization of natural-language artifacts using textual feedback. GEPA \cite{agrawal2025gepa} uses an LLM to analyze execution traces, diagnose failures, and propose targeted instruction mutations within an evolutionary search, while maintaining a Pareto frontier of promising candidates. GEPA reports substantial improvements in sample-efficiency over RL-based optimization, using up to 35$\times$ fewer rollouts than GRPO in its experiments \cite{agrawal2025gepa}. SkillOpt \cite{yang2026skillopt} performs feedback-driven optimization of textual agent skills by proposing bounded edits to agent skills and accepts edits based on held-out validation performance. 
However, iterative reflective optimization also creates an important opportunity: the improvement process itself produces experience about how an agent can be changed and what consequences those changes have. An optimization step may start with a particular instruction, identify a failure or weakness, propose a mutation, and observe the resulting change in performance. This information contains knowledge about the evolution of the agent, rather than only knowledge needed to execute an individual task: \textbf{mutation-level experience as persistent, reusable optimization knowledge}. If this experience is not explicitly represented and made available to subsequent optimization steps, useful information about previous improvement attempts may be difficult to reuse systematically. Although GEPA leverages information from prior optimization steps, it does not explicitly represent those steps as a persistent, retrievable record linking each mutation to its context, motivation, outcome, and objective-level effects \cite{agrawal2025gepa}. Recent approaches such as MemAPO \cite{liang2026memapo} and SkillOpt \cite{yang2026skillopt} also reuse experience from prior optimization steps, but organize this experience around reusable reasoning strategies, failure patterns, or textual edits rather than explicitly representing parent-to-child mutations together with their motivating reflection, outcome, and objective changes as retrievable mutation experiences.

To address this limitation, we propose \textbf{\memgepa{}}, an extension of GEPA that incorporates a persistent \textbf{Mutation Experience Memory (MEM)}. We use \textit{persistent} to mean persistent across optimization iterations within a run, rather than persistent across independent runs. MEM stores structured records of mutation experiences, capturing the parent instruction and lineage to other ancestors, the reflection motivating the change, the resulting mutation, and the corresponding changes in the optimization objective(s). This representation enables the optimizer to accumulate knowledge about parent-to-child transformations and their observed outcomes. During optimization, relevant experiences are retrieved and provided as additional context to the reflective mutation process, allowing previously observed mutation patterns to inform new candidate generation. In this way, mutation experience persists beyond the trajectory in which it was generated and can be reused across subsequent optimization iterations. 


We evaluate \memgepa{} in two complementary settings. First, we compare it with GEPA on four well-known benchmarks using two different LLMs. Second, we apply \memgepa{} to the optimization of an interactive, multi-step tool-using agent in the NVIDIA NeMo Gym \textit{workplace\_assistant} environment. This setting allows us to examine whether mutation experience remains useful when optimizing the textual components of an interactive agent operating through multiple tool-mediated steps. The results provide evidence that persistent optimization experience in \memgepa{} can support experience-driven evolution of LLM-based agents, while its effectiveness depends on the underlying model and task. More broadly, our work highlights optimization history as a potentially useful source of knowledge for engineering agentic systems that improve through repeated evaluation and modification.

We make two contributions. First, we introduce \memgepa{}, an experience-driven extension of GEPA that leverages a persistent MEM to capture and retrieve structured mutation experiences, including the context, motivation, transformation, outcome, and objective changes associated with previous optimization attempts. By incorporating these experiences into subsequent reflection, \memgepa{} enables the optimization process to reuse knowledge from previous attempts during the evolution of an LLM-based system. Second, we empirically evaluate \memgepa{} on four well-known benchmarks and on an interactive multi-step tool-using agent, demonstrating that persistent mutation experience can improve the optimization performance while exhibiting model- and task-dependent effects.

\section{Related Work}



\textbf{Reflective Prompt Optimization.} Recent methods optimize natural-language components using feedback generated from traces of task execution. TextGrad \cite{yuksekgonul2024textgrad} propagates textual feedback through a computation graph, while MIPROv2 \cite{agrawal2024mipro} and GEPA \cite{agrawal2025gepa} use LLM-based optimization to improve prompts and instructions. GEPA combines execution traces, Actionable Side Information, natural-language reflection, and evolutionary search over a Pareto frontier to propose targeted prompt mutations. However, GEPA does not explicitly represent individual mutations as persistent, structured experiences linking their motivation, transformation, outcome, and objective changes.



\textbf{Memory-Driven Prompt Optimization.} 
Recent work has incorporated persistent memory into prompt optimization. MemAPO \cite{liang2026memapo} maintains memories of successful reasoning strategies and structured error patterns, retrieving them to guide future prompt construction. SkillOpt \cite{yang2026skillopt} optimizes textual agent skills through bounded edits and validation gating, while retaining rejected edits as negative feedback. These approaches demonstrate the value of reusing information from previous optimization attempts. In contrast, \memgepa{} stores \textit{mutation-level experience}: structured records linking a parent artifact and motivating reflection to the resulting mutation, outcome, and objective changes, and retrieves these experiences during subsequent evolutionary optimization.

\textbf{Self-Evolving Agents.}
Recent work increasingly studies agents that improve through accumulated experience, reusable skills, or evolving agent artifacts. SkillOpt \cite{yang2026skillopt} optimizes agent skills through bounded edits and validation gating, while SkillOS \cite{ouyang2026skillos} learns a skill-curation policy that updates an external skill repository from accumulated task experience. Mem$^{2}$Evolve \cite{cheng2026mem2evolve} combines experience memory and asset memory to support co-evolution of agent capabilities and reusable assets. These approaches demonstrate the value of retaining experience for agent evolution. In contrast, \memgepa{} focuses on the \textit{optimization process itself}, storing lineage-aware mutation experiences that link proposed changes to their motivating reflections, outcomes, and objective changes.

\section{Method: \memgepa{}}
While GEPA maintains and evolves a population of candidate prompts, \memgepa{} augments this evolutionary optimization process with MEM, which records structured information about how the agent's behavioral specification was modified, the motivation for each modification, and its observed outcome.

\subsection{The Mutation Experience Memory (MEM)}

The core component of our method is MEM, a persistent memory that stores structured records of prior proposed mutations to the prompt (i.e., optimization attempts) during a run of the optimization algorithm, i.e., GEPA. Each entry is represented as a \emph{Mutation Experience Unit} (MEU):

\begin{equation}
MEU=(P,R,M,O,\Delta),
\end{equation}
where, \textbf{$P$ (Parent)} is the candidate prompt or instruction before mutation. \textbf{$R$ (Reflection)} is the rationale in natural-language generated by the optimizer to motivate the mutation. \textbf{$M$ (Mutation)} represents the textual diff representing the modification applied to the parent candidate. \textbf{$O$ (Outcome)} is the observed outcome of the mutation, indicating whether the generated candidate was \textit{accepted} or \textit{rejected} by the optimization process. 
A candidate that shows improvement on a minibatch of tasks is subsequently evaluated on the validation split; the mutation is \textit{accepted} only when the resulting candidate satisfies GEPA's population/archive update criteria on validation. Otherwise, it is \textit{rejected}. 
The outcome may additionally include the associated evaluation feedback and diagnostic information. Finally, \textbf{$\Delta$ (Objective Deltas)} is a vector that describes the change in each optimization objective relative to the parent candidate. The deltas are computed from the evaluations of the parent and mutated candidates on the \emph{same evaluation minibatch}, ensuring that the recorded differences reflect the effect of the mutation rather than differences in the sampled evaluation data. The key distinction from storing candidate prompts alone is that an MEU represents the transformation experience between a parent and its mutated child, together with the rationale and observed consequences of that transformation.

For \textbf{Mutation}, $M$ represents the textual transformation applied to the parent candidate to obtain the newly generated candidate. Given a parent prompt $P$ and its mutated version $P'$, the mutation is computed as a textual diff:
\begin{equation}
M = \operatorname{Diff}(P,P').
\end{equation}
The diff identifies the edits introduced by the optimizer, such as inserted, deleted, or replaced text, together with their locations in the parent prompt.

This representation allows the optimizer to reuse information from both successful and unsuccessful mutation attempts when generating future candidates. For failed mutations, the rationale is to provide the reflection model with explicit evidence of failed attempts and their observed outcomes, which may help guide subsequent mutation decisions. Other approaches such as SkillOpt \cite{yang2026skillopt} also retain feedback from previous edits, including rejected edits, but MEM is specifically designed to represent mutation-level experience for reflective evolutionary search.

\subsection{The Retrieval-Guided Mutation Loop}
\begin{figure}[t]
    \centering

        \includegraphics[width=\columnwidth]{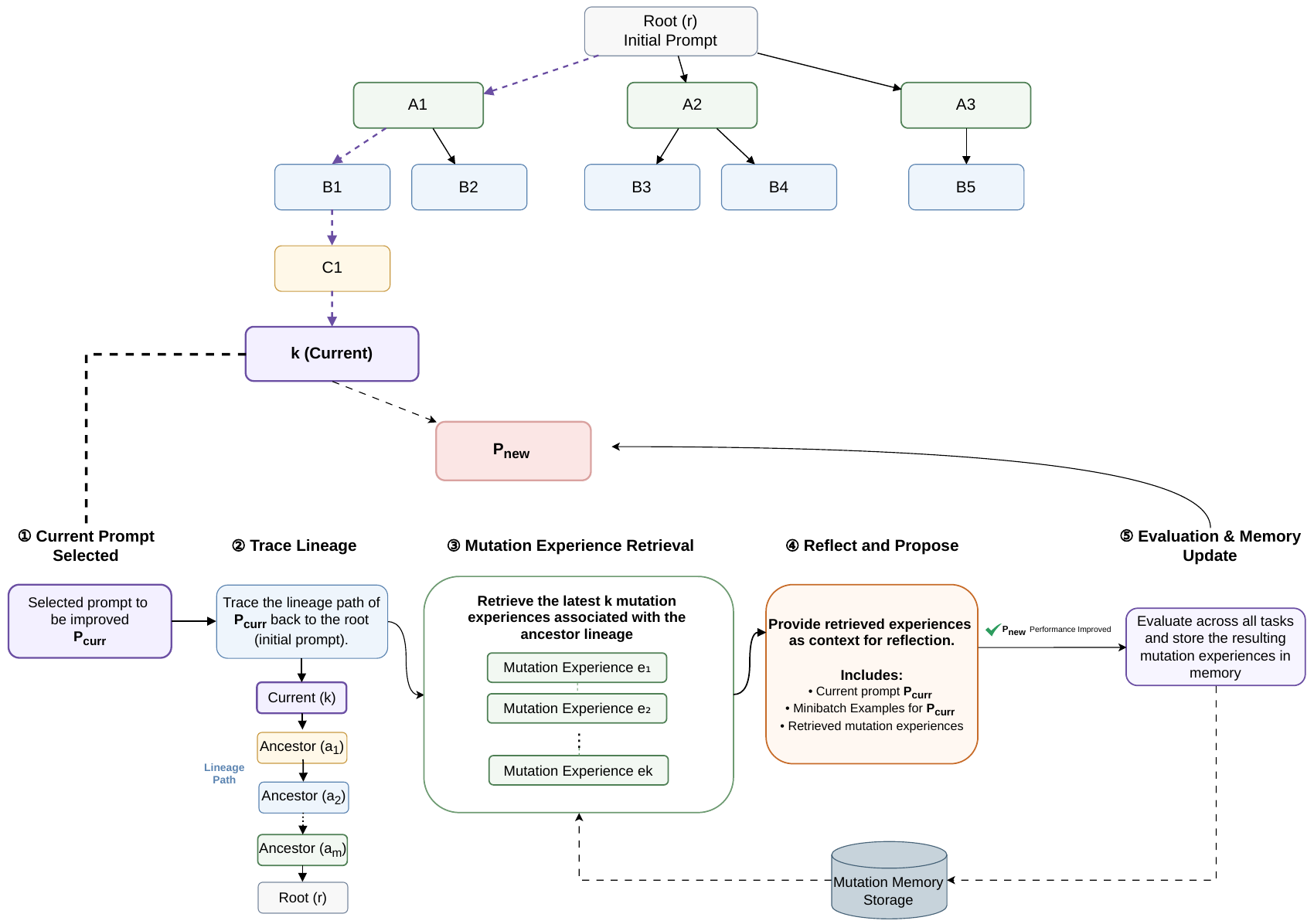}
    \caption{\memgepa{} evolution loop. Mutation experiences are retrieved along the selected candidate's lineage, incorporated into reflection, and stored after evaluation.}
\label{fig:lineage_flow}
\end{figure}

In \memgepa{}, the evolutionary loop of GEPA is modified to include a lineage-aware retrieval step before reflection. The process follows these stages: 

\begin{enumerate}
    \item \textbf{Selection:} A candidate prompt is sampled from the pool.
    \item \textbf{Experience Retrieval:} 
    We leverage the candidate's lineage information maintained by the underlying optimization framework (i.e., GEPA) \cite{dspygepadepth}, where each candidate prompt is associated with its parent candidate, forming a directed parent-to-child lineage. Each non-root candidate is associated with a corresponding MEU that records the parent prompt, reflection, mutation, outcome, and observed objective deltas. When a candidate prompt is selected for reflection, we traverse its lineage backward through its ancestors and retrieve the MEUs associated with the candidates along this lineage. The MEUs retrieved are ordered chronologically, and the $k$ most recent MEUs are used as a historical mutation context for the current reflection, where $k$ is determined by the available context budget. This lineage-based retrieval provides the reflection process with the mutation trajectory that led to the current candidate while excluding experiences from unrelated branches. Unlike global memory retrieval, lineage-aware retrieval restricts the historical context to mutations that contributed to the evolution of the selected candidate, preserving its evolutionary trajectory while avoiding experiences from unrelated branches. An illustrative example of lineage-based retrieval is provided in Figure \ref{fig:lineage_flow}.
    
    
    \item \textbf{Experience-Augmented Reflection:} The retrieved experiences are appended to the reflection prompt as "examples of previous mutations". This provides the reflection model with concrete evidence of what has worked or failed in similar optimization contexts. Reflection prompt of \memgepa{} clarifies for the reflection model on how to leverage retrieved experiences. 
    \item \textbf{Mutation and Evaluation:} Guided by the reflection and the retrieved experiences, the optimizer proposes a new mutation, following GEPA's reflection-driven mutation process. The resulting candidate is then evaluated on a minibatch of tasks. 
    \item \textbf{Memory Update:} After the candidate is evaluated and its optimization outcome is determined, the mutation experience is recorded as a new MEU, including the parent prompt, reflection, mutation, outcome, and observed objective deltas. The MEU is associated with the generated candidate and persisted in MEM, making it available for lineage-based retrieval in subsequent iterations.
\end{enumerate}

Figure~\ref{fig:lineage_flow} illustrates the overall workflow of mutation experience retrieval in \memgepa{}. Starting from a selected candidate prompt, \memgepa{} traces its lineage to identify ancestor candidates and retrieves the mutation experiences associated with them. The retrieved experiences are incorporated into the reflection context to guide the generation of a new mutation. After evaluation, the resulting mutation experience is stored in memory and can be retrieved in subsequent iterations. 

\section{Experimental Design}
Our evaluation investigates whether persistent mutation-level experiences can improve reflective prompt optimization. Specifically, we ask: To what extent does incorporating a persistent, lineage-aware MEM improve the reflective prompt optimization? We evaluate this question in two complementary settings. First, we evaluate \memgepa{} on the benchmarks used in the original GEPA study~\cite{agrawal2025gepa}, following the same experimental protocol. Second, we evaluate \memgepa{} in the optimization of a complex interactive agent operating in a multi-step tool-use environment. For this study, MEM-GEPA does not use GEPA's merge operation; therefore, each mutation experience is associated with a single parent lineage, while the MEM representation can potentially be extended to accommodate mutation experiences associated with multiple parent candidates.

\subsection{Evaluation on the GEPA Benchmark Suite}
\label{sec:gepa-suite}
To allow a controlled comparison with GEPA, we closely follow the experimental protocol described by the GEPA authors~\cite{agrawal2025gepa, gepaartifact}. 
Following GEPA, we use a train/validation/test split. The optimizer uses training examples to generate feedback and propose mutations, while validation examples are used only for candidate evaluation and selection, not for generating feedback or mutations. The held-out test split is used exclusively for final evaluation of the validation-selected candidate. We evaluate across four well-known benchmarks: HotpotQA~\cite{yang2018hotpotqa} (multi-hop reasoning), IFBench~\cite{pyatkin2025generalizing} (instruction following), LiveBench-Math~\cite{white2025livebench} (Math), and HoVer \cite{jiang2020hover} (retrieval-augmented verification), using the corresponding settings and feedback functions provided as part of the experimental setup of GEPA~\cite{gepaartifact}. Experiments are conducted with two open-weight LLMs with different sizes and architectures: Qwen3-8B \cite{qwen3} and Mistral-Small-3.2-24B (Mistral3.2-24B) \cite{mistralsmall32_2025} with a maximum context length of 8,192 tokens. For both models, we use a temperature of 0.6, top-$p$ of 0.95, and top-$k$ of 20. GEPA uses a minibatch size of 3, with the training split serving as the feedback set and the validation split as the Pareto-selection set. The optimization budget is matched with the rollout budget per-benchmark used in the original GEPA study~\cite{agrawal2025gepa}. For all runs, MEM-GEPA retrieves the three most recent MEUs ($k$=3).  

For comparison, we include the optimizers evaluated in the GEPA study, namely MIPROv2~\cite{agrawal2024mipro}, GEPA, and GEPA+Merge, as well as the corresponding baseline results. Under the same experimental protocol, we ran all optimizers for three independent runs with three different seeds. Using the same experimental setup gives us the opportunity to fairly compare optimizers and, in particular, observe the differences between GEPA and \memgepa{} that primarily reflect the effect of augmenting the optimization process with persistent mutation-level experience. 

\subsection{Agent Optimization in a Multi-Step Tool-Use Environment}

We also evaluate \memgepa{} in the optimization of an interactive tool-using agent. We use the NVIDIA NeMo Gym \textit{workplace\_assistant}~\cite{nemo-gym}, a multi-step agentic tool-use environment in which an LLM-based agent executes business tasks in a simulated workplace setting. Unlike the benchmarks considered in Section \ref{sec:gepa-suite}, task completion in this setting requires the agent to interact with an external environment through sequences of actions and tool calls. Agent performance therefore depends on its ability to reason over task state, select appropriate tools, provide valid tool arguments, and respond appropriately to intermediate outcomes. For these experiments, $k$ is set to 5 (retrieved MEUs).

We evaluate the agent on a subset of 300 tasks randomly selected from the \textit{workplace\_assistant} environment. For both GEPA and \memgepa{}, we use an 80--20 train-validation split, with 240 tasks used for optimization and 60 tasks reserved for validation. The training tasks provide the feedback used to guide prompt mutations, while the validation tasks are held out from optimization (not used to generate mutations) and used to evaluate candidate prompts during optimization. 

\textbf{Environment.}
The \textit{workplace\_assistant} environment contains a sandbox with five databases, 27 available tools, and 690 tasks~\cite{nemo-gym}. The tasks cover common workplace activities, including email management, calendar operations, project management, and analytics queries. For each task, the agent interacts with the environment through a sequence of actions and tool calls before producing a final response. The resulting execution is evaluated using the environment's configured evaluation procedure, which assigns a binary reward of $1$ for task success and $0$ for task failure~\cite{nemo-gym}.

\textbf{Agent and Model.}
We use the same agent configuration for GEPA and \memgepa{}, with Qwen3-8B~\cite{qwen3} serving as both the execution model and reflection model with a temperature of 0.6. Both methods optimize the same \textit{workplace\_assistant} agent using the same environment and evaluation procedure. The optimization target is restricted to the root agent system prompt, which is initialized with the system prompt provided by the default configuration of \textit{workplace\_assistant} in NeMo Gym \cite{nemo-gym}. All tool definitions and other agent components remain unchanged throughout optimization.

\textbf{Actionable Side Information (ASI).}
Both GEPA and \memgepa{} receive the same task-level ASI during the reflection process. 
The reflection model receives the task instance, the agent's interaction trajectory, its final response, and the reward assigned by the environment. This information exposes not only the final outcome of the task, but also the sequence of actions and tool interactions that produced it, allowing the reflection model to identify failures that arise during the execution.

\section{Results}

We compare MEM-GEPA against the baseline (the initial prompt without further optimization) and several existing optimization methods, including MIPROv2~\cite{agrawal2024mipro}, GEPA~\cite{agrawal2025gepa}, and GEPA+Merge~\cite{agrawal2025gepa}. We first present results on the GEPA benchmark suite, followed by results in the agent optimization setting. Finally, we analyze the use of MEUs in MEM-GEPA and examine their role in the optimization process.

\subsection{Benchmark suite}
Table~\ref{tab:testscore-memgepa} reports the results obtained on all benchmarks averaged over three independent runs. Besides the score on test split and best score on the validation one, we also report the number of rollouts required by each method to identify its best-performing candidate on the validation split (``Rollouts to Best Val.''). This number of rollouts provides an indication of how quickly each optimizer reaches its best observed validation performance. This validation-selected candidate is subsequently evaluated over the held-out test split, so the reported test score corresponds to the same rollout count. The bold indicates the highest validation score, the fewest rollouts to the best validation performance, and the highest test score for each setting.

\begin{table}[t]
\centering
\caption{Rollout efficiency and performance on benchmarks.}
\label{tab:testscore-memgepa}
\resizebox{\columnwidth}{!}{%
\begin{tabular}{ll lrrr}
\toprule
\multirow{3}{*}{\rotatebox{90}{Dataset}} & \multirow{3}{*}{Model} & \multirow{3}{*}{Method} &
\multirow{3}{1.7cm}{\centering Best Val. (Mean $\pm$ Std.)} &
\multirow{3}{1.8cm}{\centering Rollouts to Best Val. (Mean $\pm$ Std.)} &
\multirow{3}{1.7cm}{\centering Test \\ (Mean $\pm$ Std.)} 
\\ \\ \\
\midrule
\multirow{10}{*}{\rotatebox{90}{HotpotQA}}
& \multirow{5}{*}{Mistral3.2-24B}
& Baseline
& -
& -
& 51.78 $\pm$ 1.68 \\

& & MIPROv2
& 64.56 $\pm$ 0.51
& 4,664 $\pm$ 978
& 60.00 $\pm$ 0.00 \\

& & GEPA
& 65.00 $\pm$ 2.60
& 5,964 $\pm$ 552
& 60.89 $\pm$ 1.64 \\

& & GEPA+Merge
& \textbf{66.00 $\pm$ 1.53}
& 4,277 $\pm$ 1711
& 63.67 $\pm$ 5.21 \\

& & MEM-GEPA
& 65.00 $\pm$ 1.15
& \textbf{3,772 $\pm$ 275}
& \textbf{64.22 $\pm$ 1.02} \\

\cline{3-6}
& \multirow{5}{*}{Qwen3-8B}
& Baseline
& -
& -
& 40.22 $\pm$ 1.39 \\

& & MIPROv2
& 58.22 $\pm$ 2.50
& \textbf{2,444 $\pm$ 1628}
& 58.89 $\pm$ 1.84 \\

& & GEPA
& \textbf{61.44 $\pm$ 2.71}
& 4,406 $\pm$ 2,089
& 58.67 $\pm$ 2.08 \\

& & GEPA+Merge
& 59.11 $\pm$ 3.65
& 4,867 $\pm$ 847
& 58.56 $\pm$ 3.17 \\

& & MEM-GEPA
& 60.11 $\pm$ 3.24
& 5,372 $\pm$ 2,375
& \textbf{60.78 $\pm$ 2.70} \\

\midrule

\multirow{10}{*}{\rotatebox{90}{HoVer}}
& \multirow{5}{*}{Mistral3.2-24B}
& Baseline
& -
& -
&  38.89 $\pm$ 2.34 \\

& & MIPROv2
& 52.22 $\pm$ 2.50
& 3,134 $\pm$ 1,817
& 46.89 $\pm$ 4.84 \\

& & GEPA
& 49.44 $\pm$ 1.90
& 4,226 $\pm$ 2,066
& 46.00 $\pm$ 0.88 \\

& & GEPA+Merge
& \textbf{54.67 $\pm$ 4.63}
& 4,251 $\pm$ 2065
& 43.00 $\pm$ 2.73 \\ 

& & MEM-GEPA
& 52.78 $\pm$ 2.46
& \textbf{3,106 $\pm$ 236}
& \textbf{48.33 $\pm$ 1.77} \\
\cline{3-6}
& \multirow{5}{*}{Qwen3-8B}
& Baseline
& -
& -
& 36.33 $\pm$ 1.77\\

& & MIPROv2
& 48.00 $\pm$ 0.88
& 5,306 $\pm$ 1981
& 46.33 $\pm$ 0.67 \\

& & GEPA
& 51.67 $\pm$ 2.03
& \textbf{3,870 $\pm$ 1,384}
& 49.00 $\pm$ 0.67 \\

& & GEPA+Merge
& 50.34 $\pm$ 0.58
& 4,815 $\pm$ 1,560
& 49.67 $\pm$ 1.67 \\

& & MEM-GEPA
& \textbf{52.56 $\pm$ 1.64}
& 4,086 $\pm$ 2,397
& \textbf{51.11 $\pm$ 1.95} \\

\midrule

\multirow{10}{*}{\rotatebox{90}{IFBench}}
& \multirow{5}{*}{Mistral3.2-24B}
& Baseline
& -
& -
&  37.81 $\pm$ 1.03 \\
& & MIPROv2
& \textbf{86.36 $\pm$ 0.44}
& 2,470 $\pm$ 473
& 40.42 $\pm$ 0.35 \\
& & GEPA
& 81.60 $\pm$ 4.59
& 2,662 $\pm$ 383
& 39.63 $\pm$ 2.40 \\

& & GEPA+Merge
& 76.74 $\pm$ 5.23
& 2,744 $\pm$ 731
& 41.78 $\pm$ 0.69 \\

& & MEM-GEPA
& 83.81 $\pm$ 3.14
& \textbf{2,122 $\pm$ 335}
& \textbf{42.63 $\pm$ 0.43} \\

\cline{3-6}
& \multirow{5}{*}{Qwen3-8B}
& Baseline
& -
& -
& \textbf{38.77 $\pm$ 1.63}\\
& & MIPROv2
& 75.53 $\pm$ 2.46
& 2,251 $\pm$ 1496
& 36.45 $\pm$ 3.35 \\
& & GEPA
& 78.33 $\pm$ 1.55
& \textbf{2,028 $\pm$ 1,179}
& 36.28 $\pm$ 4.03 \\

& & GEPA+Merge
& 77.40 $\pm$ 5.55
& 2,979 $\pm$ 470
& 35.49 $\pm$ 2.70 \\

& & MEM-GEPA
& \textbf{78.42 $\pm$ 2.27}
& 2,338 $\pm$ 1,496
& 38.27 $\pm$ 2.13 \\

\midrule

\multirow{10}{*}{\rotatebox{90}{LiveBench-Math}}
& \multirow{5}{*}{Mistral3.2-24B}
& Baseline
& -
& -
&  36.61 $\pm$ 1.69 \\
& & MIPROv2
& 51.82 $\pm$ 2.90
& 1,029 $\pm$ 891
& 37.73 $\pm$ 3.07 \\
& & GEPA
& \textbf{51.86 $\pm$ 1.69}
& 1,429 $\pm$ 321
& 36.57 $\pm$ 1.51 \\

& & GEPA+Merge
& 50.69 $\pm$ 1.13
& \textbf{802 $\pm$ 677}
& 36.35 $\pm$ 2.99 \\

& & MEM-GEPA
& 51.50 $\pm$ 1.82
& 1,136 $\pm$ 650
& \textbf{39.17 $\pm$ 1.50} \\

\cline{3-6}
& \multirow{5}{*}{Qwen3-8B}
& Baseline
& -
& -
&  55.81 $\pm$ 1.37\\
& & MIPROv2
& \textbf{74.90 $\pm$ 3.08}
& 1,324 $\pm$ 343
& \textbf{60.55 $\pm$ 2.26} \\
& & GEPA
& 72.80 $\pm$ 2.99
& \textbf{816 $\pm$ 414}
& 59.61 $\pm$ 1.09 \\

& & GEPA+Merge
& 73.49 $\pm$ 2.90
& 1,112 $\pm$ 265
& 58.88 $\pm$ 1.42 \\

& & MEM-GEPA
& 71.51 $\pm$ 4.07
& 1,141 $\pm$ 255
& 56.98 $\pm$ 2.53 \\

\bottomrule
\end{tabular}%
}
\end{table}
\vspace{6pt}

As shown in Table~\ref{tab:testscore-memgepa}, MEM-GEPA achieves competitive results across the four benchmarks, with performance varying across models and tasks. For Mistral3.2-24B, MEM-GEPA obtains the highest mean test score on all four benchmarks, improving over GEPA by 3.33, 2.33, 3.00, and 2.60 percentage points on HotpotQA, HoVer, IFBench, and LiveBench-Math, respectively. For Qwen3-8B, MEM-GEPA achieves the highest mean test performance among the optimization methods on HotpotQA and HoVer, with improvements of 2.11 percentage points on each benchmark over GEPA. However, it does not outperform the initial baseline on IFBench or MIPROv2 on LiveBench-Math. These results indicate that the benefits of retaining mutation experience depend on both the underlying model and the task, rather than yielding uniform improvements across all settings. Notably, the highest validation score does not always correspond to the highest test score, reinforcing the importance of evaluating validation-selected candidates on a held-out test split.

Regarding optimization budget, MEM-GEPA requires the fewest rollouts to identify its best validation candidate in three of the eight model--benchmark settings, all involving Mistral3.2-24B (HotpotQA, HoVer, and IFBench). In the remaining settings, other optimizers identify their best validation candidate with fewer rollouts. Thus, although MEM-GEPA can reach its best observed validation performance with fewer rollouts in several settings, this advantage is not consistent across models and benchmarks. 

\begin{figure*}[t]
\centering

\subfloat[HotpotQA-Qwen]{%
    \includegraphics[width=0.22\textwidth]{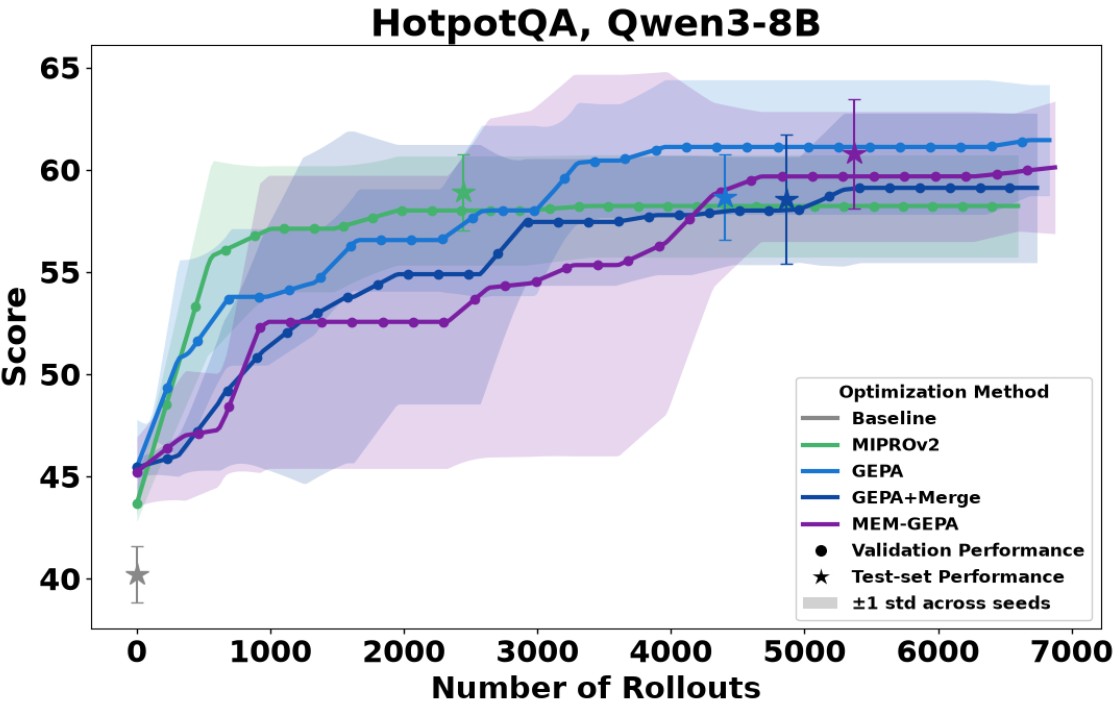}%
    \label{fig:qwen_hotpotqa_rollouts}
}
\hfill
\subfloat[IFBench-Qwen]{%
    \includegraphics[width=0.22\textwidth]{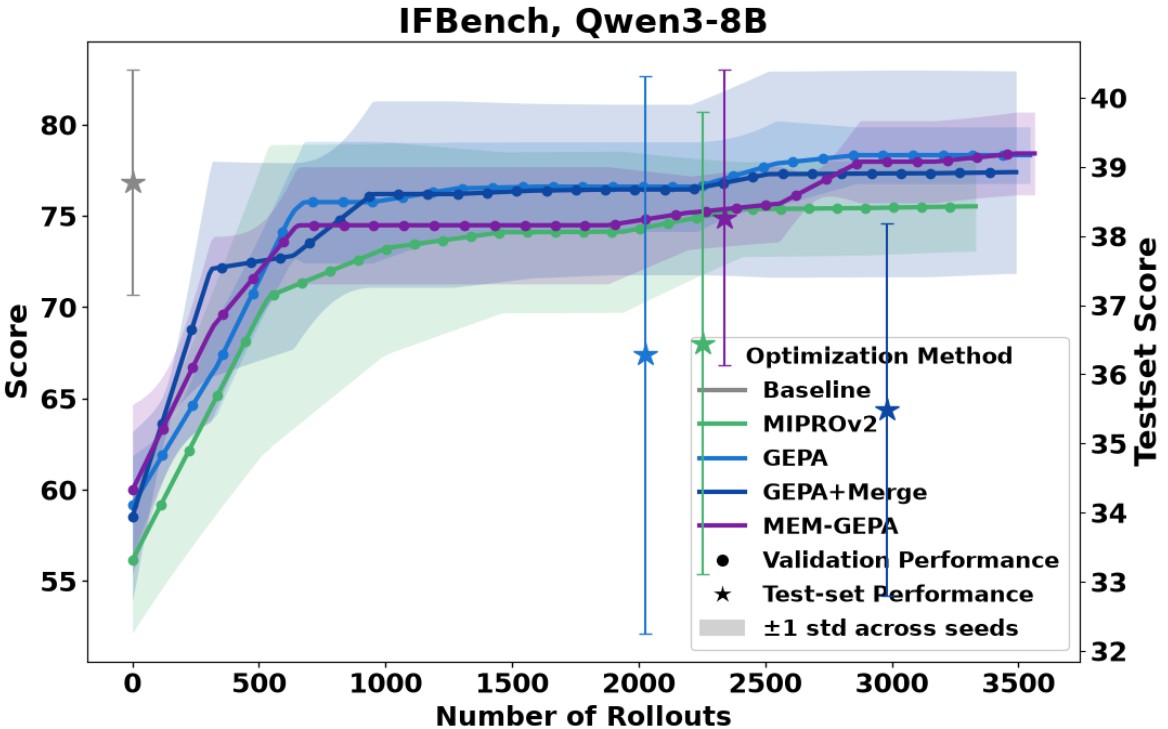}%
    \label{fig:qwen_ifbench_rollouts}
}
\hfill
\subfloat[HoVer-Qwen]{%
    \includegraphics[width=0.22\textwidth]{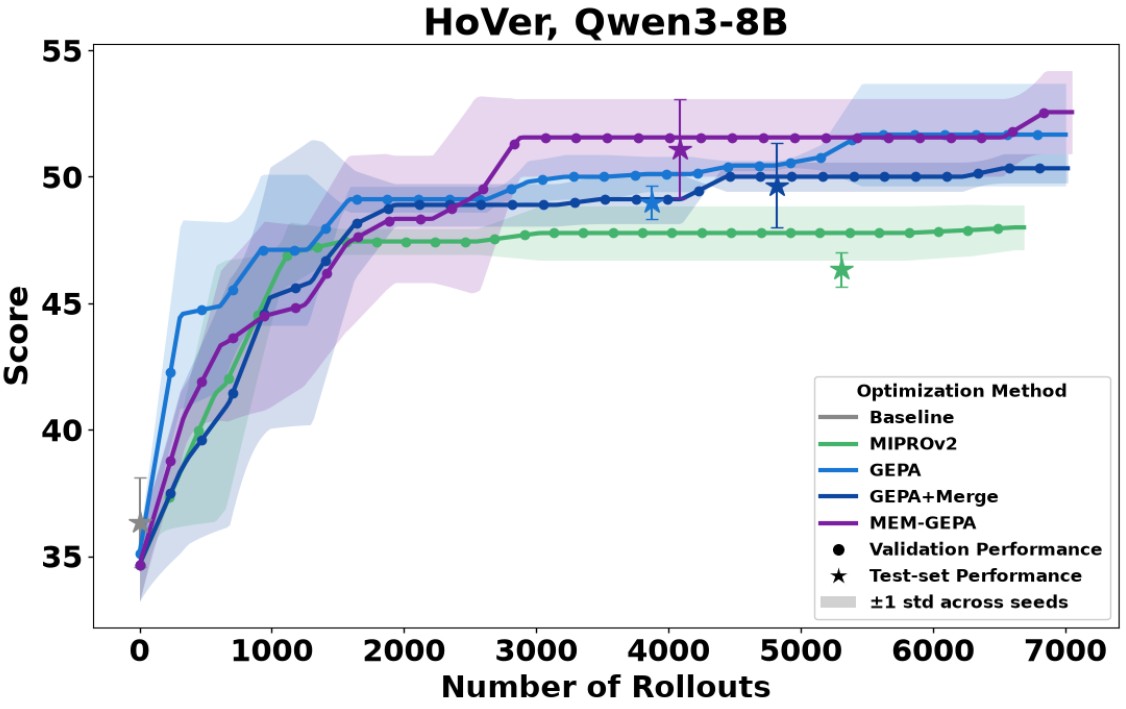}%
    \label{fig:qwen_hover_rollouts}
}
\hfill
\subfloat[LiveBenchMath-Qwen]{%
    \includegraphics[width=0.22\textwidth]{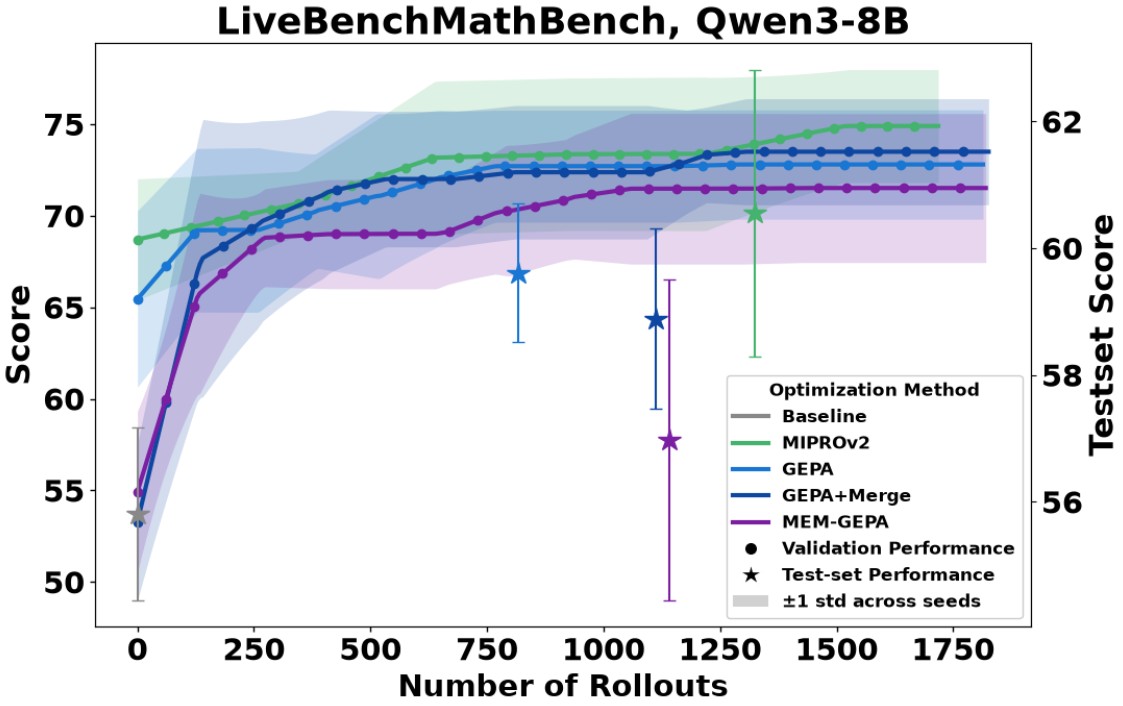}%
    \label{fig:qwen_livebench_math_rollouts}
}
\par
\subfloat[HotpotQA-Mistral]{%
    \includegraphics[width=0.22\textwidth]{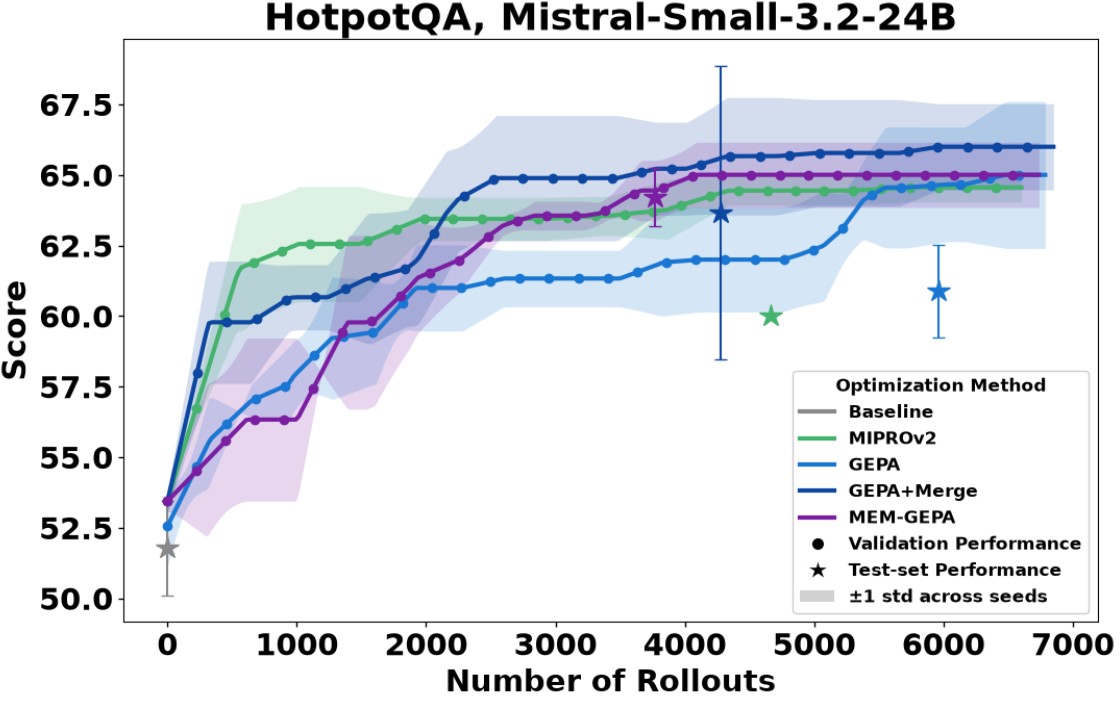}%
    \label{fig:mistral_hotpotqa_rollouts}
}
\hfill
\subfloat[IFBench-Mistral]{%
    \includegraphics[width=0.22\textwidth]{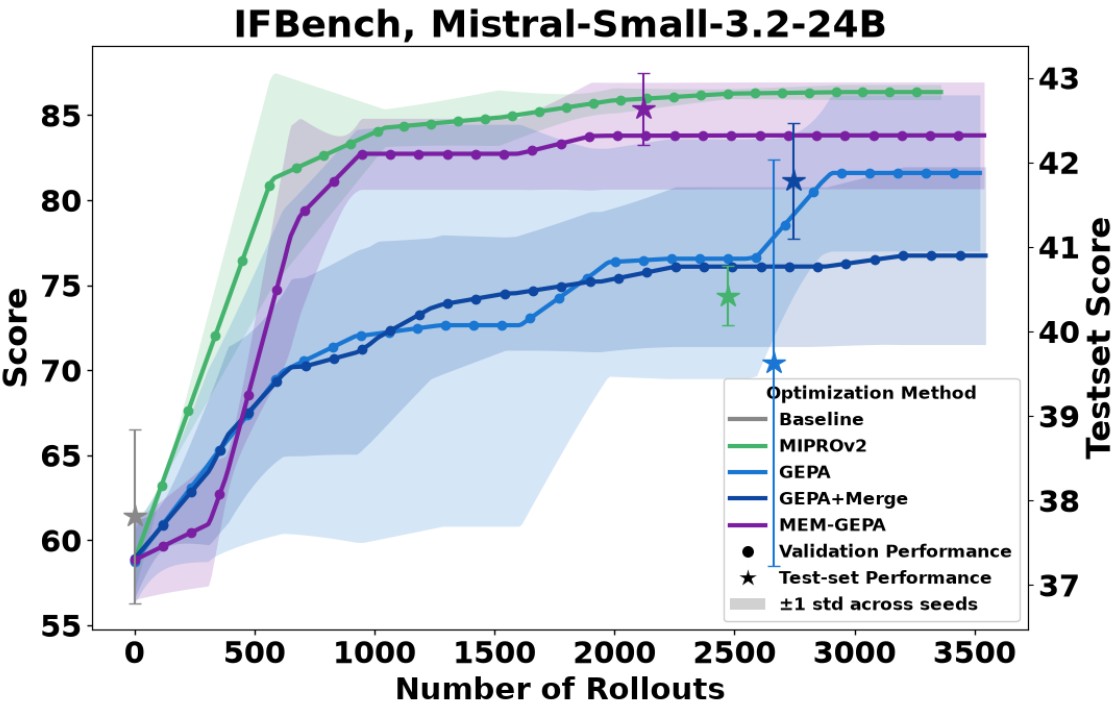}%
    \label{fig:mistral_ifbench_rollouts}
}
\hfill
\subfloat[HoVer-Mistral]{%
    \includegraphics[width=0.22\textwidth]{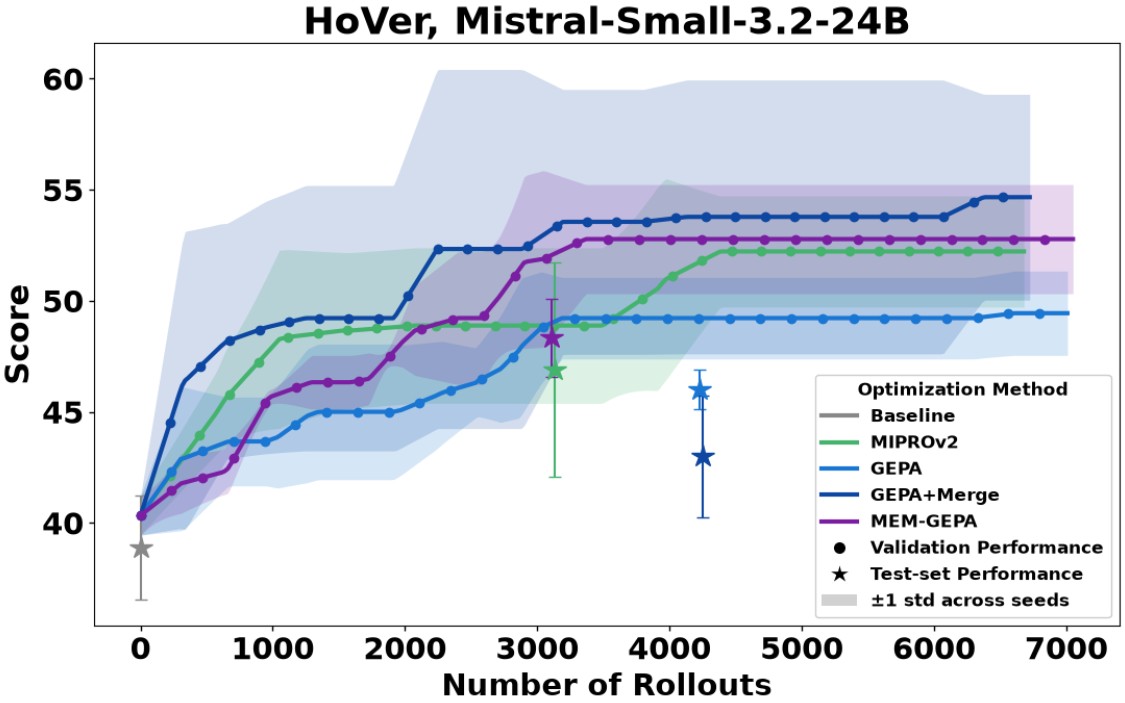}%
    \label{fig:mistral_hover_rollouts}
}
\hfill
\subfloat[LiveBenchMath-Mistral]{%
    \includegraphics[width=0.22\textwidth]{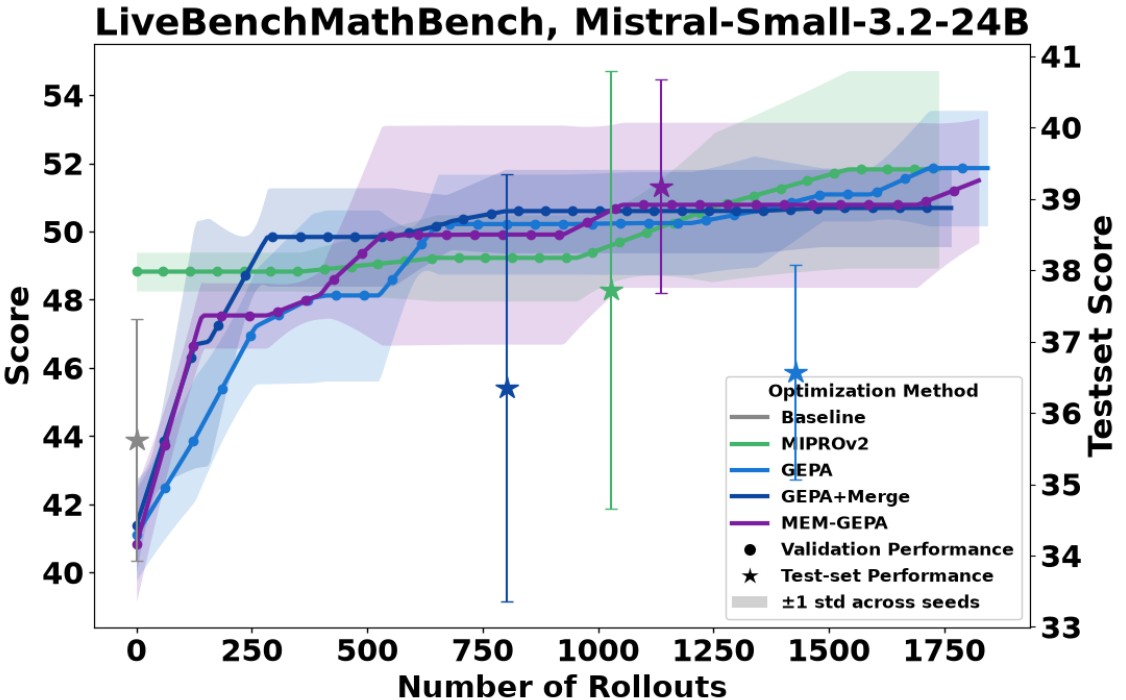}%
    \label{fig:mistral_livebench_math_rollouts}
}

\caption{Comparison of optimization behavior on Qwen3-8B and Mistral3.2-24B as the number of rollouts increases on different benchmarks.}
\label{fig:rollout_vs_score_qwen_mistral}
\end{figure*}

Figure~\ref{fig:rollout_vs_score_qwen_mistral} illustrates the optimization trajectories of the different methods as the rollout budget increases for Qwen3-8B and Mistral3.2-24B. For Qwen3-8B, MEM-GEPA improves substantially over the initial baseline on three of the four benchmarks. On HotpotQA (Figure~\ref{fig:qwen_hotpotqa_rollouts}), it improves progressively and reaches a final validation performance competitive with GEPA and GEPA+Merge. On IFBench (Figure~\ref{fig:qwen_ifbench_rollouts}), MEM-GEPA improves during optimization, although its final validation performance remains slightly below the initial baseline. On HoVer (Figure~\ref{fig:qwen_hover_rollouts}), MEM-GEPA achieves the strongest final validation performance among the evaluated methods. On LiveBench-Math (Figure~\ref{fig:qwen_livebench_math_rollouts}), MEM-GEPA improves over the baseline but remains below MIPROv2 and GEPA+Merge in final validation performance. Overall, these trajectories show that MEM-GEPA improves over the initial baseline in most settings, although the improvements are not uniform across benchmarks and models.

For Mistral3.2-24B, MEM-GEPA also demonstrates substantial improvements over the initial baseline, with particularly competitive results across the four benchmarks. On HotpotQA (Figure~\ref{fig:mistral_hotpotqa_rollouts}), MEM-GEPA progressively improves and approaches the final validation performance of GEPA and GEPA+Merge. On IFBench (Figure~\ref{fig:mistral_ifbench_rollouts}), it achieves strong improvements over the baseline, although MIPROv2 maintains the highest final validation performance. On HoVer (Figure~\ref{fig:mistral_hover_rollouts}), MEM-GEPA improves substantially but remains below GEPA+Merge. Finally, on LiveBench-Math (Figure~\ref{fig:mistral_livebench_math_rollouts}), MEM-GEPA achieves competitive validation performance, approaching the results of MIPROv2 and GEPA. These trajectories complement the benchmark-level results in Table~\ref{tab:testscore-memgepa}, where MEM-GEPA achieves the highest mean test performance across all four benchmarks with Mistral3.2-24B.

\begin{table}[t]
\centering
\caption{Test Score Comparison of Lineage-Aware and Random Retrieval.}
\label{tab:RR-benchmarks}
\small
\resizebox{0.9\columnwidth}{!}{%
\begin{tabular}{p{2.9cm}cccc}
\toprule
& \multicolumn{2}{c}{HotpotQA} & \multicolumn{2}{c}{IFBench} \\
\cmidrule(lr){2-3} \cmidrule(lr){4-5}
& Lineage-Aware & Random & Lineage-Aware & Random \\
\midrule
Qwen3-8B
& 60.33 & 58.67
& 40.48 & 38.44 \\

Mistral3.2-24B
& 64.00 & 60.67
& 42.18 & 37.41 \\

\bottomrule
\end{tabular}
}
\end{table}

To investigate the contribution of lineage-aware retrieval in MEM-GEPA, we compare it against a variant that retrieves MEUs randomly rather than following the current candidate's optimization lineage. Table~\ref{tab:RR-benchmarks} reports the test performance of both retrieval strategies on HotpotQA and IFBench using Qwen3-8B and Mistral3.2-24B across one run. Lineage-aware retrieval outperforms random retrieval in all four reported model–benchmark comparisons. 
These results suggest that the benefits of mutation experience depend not only on retaining historical mutations but also on retrieving experiences relevant to the current candidate's optimization lineage. Random retrieval, which does not account for the evolutionary relationship between candidates, does not achieve comparable performance.

Taken together, the results suggest that mutation experience can improve the quality of evolved prompts and, in some settings, reduce the optimization effort required to identify strong candidates, while its effectiveness remains model- and task-dependent. For Qwen3-8B, MEM-GEPA improves over the initial baseline on three of the four benchmarks and achieves the highest test performance on HotpotQA and HoVer. For Mistral3.2-24B, the improvements are more consistent: MEM-GEPA achieves the highest test performance across all four benchmarks, outperforming the other evaluated methods. Moreover, MEM-GEPA identifies its best validation candidate with the fewest rollouts in three of the eight model--benchmark settings. These results provide evidence that retaining and reusing mutation experience can benefit agent optimization, although the magnitude of these benefits depends on the underlying model and task. We further investigate this observation in Section \ref{sec:analysis}.

\subsection{Agent Optimization}

\begin{figure}[t]
\centering
\includegraphics[width=0.85\columnwidth]
{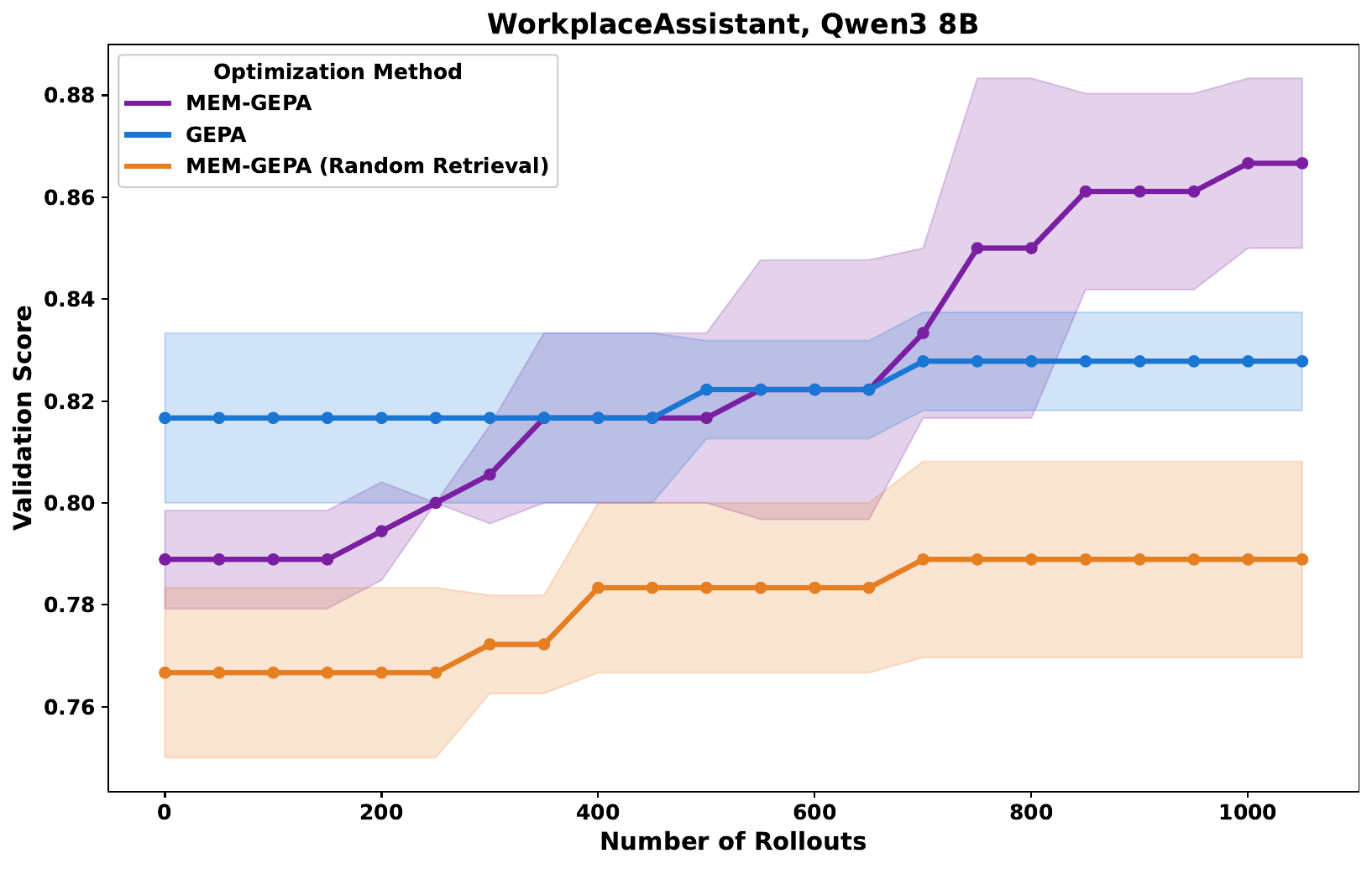}
\caption{
Comparison of agent optimization performance on the \textit{workplace\_assistant} environment from NeMo Gym~\cite{nemo-gym} using Qwen3-8B as the number of rollouts increases averaged over three independent runs: the solid lines represent the mean validation performance at each rollout checkpoint, while the shaded regions denote one standard deviation around the mean.
}
\label{fig:gepa_memory_comparison_by_rollouts}
\end{figure}

Figure~\ref{fig:gepa_memory_comparison_by_rollouts} shows the validation performance of MEM-GEPA, GEPA, and MEM-GEPA with Random Retrieval (RR) as the number of environment rollouts increases, averaged across three independent runs. MEM-GEPA achieves the highest mean validation performance, reaching 86.67\% $\pm$ 1.67 at 1,000 rollouts. In comparison, GEPA reaches a best mean validation score of 82.78\% $\pm$ 0.96 at 700 rollouts, while MEM-GEPA with random retrieval achieves 78.89\% $\pm$ 1.92, also at 700 rollouts. At their respective best-performing checkpoints, MEM-GEPA improves mean validation performance by 3.89 percentage points over GEPA and 7.78 percentage points over random retrieval. Although MEM-GEPA requires additional rollouts to reach its best observed performance, the other two optimizers achieve their best mean validation scores at the 700-rollout checkpoint. This suggests that MEM-GEPA can benefit from a larger optimization budget, whereas the additional rollouts do not yield higher best mean validation scores for the other configurations. Similar to benchmark suite, the comparison with random retrieval further highlights the importance of how historical mutation experiences are retrieved. Randomly retrieving historical experiences does not reproduce the improvement achieved by MEM-GEPA, suggesting that simply incorporating past mutations is insufficient. 
These results provide evidence that structured, lineage-aware retrieval contributes to the observed improvement in agent optimization.

\subsection{Analysis of Mutation Experiences}
\label{sec:analysis}
\subsubsection{Sensitivity to Retrieval Size}
In \memgepa{}, \(k\) denotes the number of most recent MEUs, retrieved in chronological order and provided as historical context for the current reflection. We investigate the effect of retrieval size using the HotpotQA and IFBench benchmarks described in Section~\ref{sec:gepa-suite}, with Qwen3-8B and Mistral3.2-24B.

Table~\ref{tab:kvalues} reports the best validation performance, the number of rollouts required to reach it, and the corresponding test performance for \(k \in \{3,5,7\}\). The results show no uniformly optimal retrieval size across models and benchmarks. On HotpotQA, \(k=3\) achieves the highest test performance for both models, although the best validation performance is obtained with \(k=3\) for Mistral3.2-24B and \(k=7\) for Qwen3-8B. On IFBench, \(k=3\) again achieves the highest test performance for both models, whereas \(k=5\) yields the highest validation performance for both. So, the retrieval size yielding the highest validation performance does not necessarily result in the highest test performance. Furthermore, the number of rollouts required to reach the best validation performance varies across configurations, with no consistent relationship between retrieval size and optimization effort. Overall, these results suggest that the effect of retrieved mutation experience depends on both the underlying model and the task, and that retrieving more MEUs does not necessarily improve optimization performance.

\begin{table}[t]
\centering
\caption{Effect of Retrieval Size on Optimization Performance}
\label{tab:kvalues}
\resizebox{0.85\columnwidth}{!}{%
\begin{tabular}{cl crrr}
\toprule
\multirow{3}{*}{\rotatebox{90}{Dataset}} & \multirow{3}{*}{Model} & \multirow{3}{1.2cm}{\centering\# of Retrieved MEUs ($k$)} &
\multirow{3}{1.1cm}{\centering Best Val.} &
\multirow{3}{1.3cm}{\centering Rollouts to Best Val.} &
\multirow{3}{0.8cm}{\centering Test} 
\\ \\ \\
\midrule
\multirow{6}{*}{\rotatebox{90}{HotpotQA}}
& \multirow{3}{*}{Mistral3.2-24B}
& 3
& \textbf{65.67}
& 4,086
& \textbf{64.00} \\

& & 5
& 62.00
& \textbf{3,480}
& 59.33 \\

& & 7
& 62.33
& 5,442
& 63.33 \\
\cline{3-6}
& \multirow{3}{*}{Qwen3-8B}
& 3
& 59.33
& \textbf{2,634}
& \textbf{60.33} \\

& & 5
& 60.00
& 6,318
& 59.67 \\

& & 7
& \textbf{60.67}
& 5,106
& 56.33 \\

\midrule

\multirow{6}{*}{\rotatebox{90}{IFBench}}
& \multirow{3}{*}{Mistral3.2-24B}
& 3
& 80.69
& 1,956
& \textbf{42.18} \\

& & 5
& \textbf{84.72}
& 3,426
& 38.10 \\

& & 7
& 79.92
& \textbf{1,890}
& 41.67 \\
\cline{3-6}
& \multirow{3}{*}{Qwen3-8B}
& 3
& 75.94
& \textbf{648}
& \textbf{40.48} \\

& & 5
& \textbf{80.00}
& 2,262
& 39.80 \\

& & 7
& 79.75
& 930
& 36.56 \\

\bottomrule
\end{tabular}%
}
\end{table}
\vspace{6pt}


We further investigate the effect of retrieval size in the agent optimization experiment by evaluating MEM-GEPA with different values of $k$. With $k=5$, MEM-GEPA achieves an average validation score of 86.67\% at 1,000 rollouts, compared with 82.22\% at 800 rollouts for $k=3$. Increasing the retrieval size to $k=7$ yields a comparable score of 86.11\% at 800 rollouts. These results suggest that larger retrieval sizes can improve validation performance, although the benefits do not necessarily increase monotonically with $k$. Moreover, the rollout budget required to achieve a given performance level varies across configurations. Together with the results of the benchmark-suite, these findings highlight the task-dependent effect of retrieval size and the need to balance optimization performance against rollout budget when selecting $k$.

\subsubsection{How Models Use Historical Mutation Experience}
To examine how MEM-GEPA utilizes historical mutation experience, we analyze the generated proposals according to how they relate to the retrieved MEUs provided as context during reflection. We employ an LLM judge (DeepSeek-V4.1-Flash~\cite{xu2026deepseek}) to assess whether and how each proposal incorporates the available historical experiences. Based on this assessment, we classify proposals into four categories:
\begin{enumerate}
    \item \textbf{Novel mutation}: The proposal introduces a new strategy, structure, or wording that is not present in the retrieved historical experiences.
    \item \textbf{Useful reuse}: The proposal meaningfully reuses or adapts a historical mutation to address the current prompt and its failure patterns, rather than simply copying it.
    \item \textbf{Redundant/copy}: The proposal copies or closely paraphrases a historical mutation without meaningful adaptation to the current optimization context.
    \item \textbf{No usage}: The proposal does not incorporate the retrieved historical experiences, either because they are empty or irrelevant, or because the model does not use them.
\end{enumerate}

Table~\ref{tab:mutation_novelty} presents the results of this analysis for one run on HotpotQA using Qwen3-8B and Mistral3.2-24B across three rollout budgets. Percentages are calculated separately for accepted/rejected proposals, using the corresponding column totals as denominators. As a first observation, useful reuse is prevalent in both models, but Mistral3.2-24B exhibits a consistently higher proportion of useful reuse among accepted proposals (57.1\%--64.4\%) than Qwen3-8B (44.2\%--50.0\%). This pattern is also observed among rejected proposals, where useful reuse accounts for 59.9\%--73.6\% of Mistral's proposals, compared with 34.1\%--40.3\% for Qwen3-8B. Qwen3-8B exhibits a higher proportion of redundant copying, particularly among rejected proposals, where it increases from 32.9\% under 7k rollouts to 54.8\% under 15k rollouts. Mistral exhibits comparatively lower redundancy across the same budgets, with corresponding proportions ranging from 15.1\% to 34.4\%. Moreover, novel mutations account for only a small fraction of proposals in both models, indicating that the models predominantly reuse or adapt historical mutation experience rather than introduce entirely new strategies. Overall, these observations suggest that the models differ in how they exploit retrieved mutation experience: Mistral more frequently incorporates historical mutations through useful adaptation, whereas Qwen exhibits more redundant reuse, particularly in rejected proposals. Importantly, useful reuse is also prevalent among rejected proposals, indicating that incorporating relevant historical experience does not necessarily translate into an accepted or successful mutation.

\begin{table*}[t]
\centering
\caption{Mutation repetition and novelty analysis across models and rollout budgets on HotpotQA.}
\label{tab:mutation_novelty}
\small
\resizebox{\textwidth}{!}{%
\begin{tabular}{lcccccccccccc}
& \multicolumn{6}{c}{Qwen3-8B}
& \multicolumn{6}{c}{Mistral3.2-24B} \\
\cmidrule(lr){2-7} \cmidrule(lr){8-13}
& \multicolumn{2}{c}{7k}
& \multicolumn{2}{c}{10k}
& \multicolumn{2}{c}{15k}
& \multicolumn{2}{c}{7k}
& \multicolumn{2}{c}{10k}
& \multicolumn{2}{c}{15k} \\
\cmidrule(lr){2-3} \cmidrule(lr){4-5} \cmidrule(lr){6-7}
\cmidrule(lr){8-9} \cmidrule(lr){10-11} \cmidrule(lr){12-13}
& Accepted & Rejected & Accepted & Rejected & Accepted & Rejected
& Accepted & Rejected & Accepted & Rejected & Accepted & Rejected \\
\midrule
Novel Mutations
& 1 (5.0\%) & 4 (4.7\%) & 1 (3.3\%) & 0 (0.0\%) & 0 (0.0\%) & 3 (1.1\%)
& 0 (0.0\%) & 3 (5.7\%) & 2 (6.7\%) & 6 (6.9\%) & 0 (0.0\%) & 3 (1.9\%) \\

Useful Reuse
& 10 (50.0\%) & 29 (34.1\%) & 14 (46.7\%) & 48 (40.3\%) & 19 (44.2\%) & 104 (38.5\%)
& 12 (57.1\%) & 39 (73.6\%) & 19 (63.3\%) & 55 (63.2\%) & 29 (64.4\%) & 94 (59.9\%) \\

Redundant/Copy
& 7 (35.0\%) & 28 (32.9\%) & 13 (43.3\%) & 62 (52.1\%) & 19 (44.2\%) & 148 (54.8\%)
& 6 (28.6\%) & 8 (15.1\%) & 6 (20.0\%) & 17 (19.5\%) & 14 (31.1\%) & 54 (34.4\%) \\

No Usage
& 2 (10.0\%) & 24 (28.2\%) & 2 (6.7\%) & 9 (7.6\%) & 5 (11.6\%) & 15 (5.6\%)
& 3 (14.3\%) & 3 (5.7\%) & 3 (10.0\%) & 9 (10.3\%) & 2 (4.4\%) & 6 (3.8\%) \\
\midrule
Total Proposals
& 20 & 85 & 30 & 119 & 43 & 270
& 21 & 53 & 30 & 87 & 45 & 157 \\
\bottomrule
\end{tabular}%
}
\end{table*}

We further examine proposal outcomes in the same experiment, as presented in Table~\ref{tab:success_failure_reuse} . While \enquote{Total Proposals} denotes the total number of generated mutation proposals, \enquote{Overpass Best Score} counts proposals that pass both minibatch and validation evaluations against their selected parent and additionally surpass the highest score achieved so far. This category is a subset of \enquote{Pass Minibatch, Pass Val.} and is therefore not mutually exclusive with it. Percentages are calculated relative to the total number of proposals for each model and rollout budget. 


Most proposals fail the minibatch evaluation, with failure rates ranging from 71.6\% to 86.3\%. Among proposals that pass minibatch evaluation, some fail subsequent validation, indicating that improvements over the selected parent on the minibatch do not always translate into validation improvements. Mistral exhibits higher proportions of proposals passing both evaluations across all three rollout budgets (12.4\%--14.5\%) than Qwen (4.2\%--11.4\%). However, only a relatively small proportion of all proposals surpass the best score achieved so far, ranging from 1.6\% to 5.7\% for Qwen and from 5.5\% to 6.8\% for Mistral. The test scores also show different patterns across the two models: Mistral's score increases from 59.33 to 66.0 as the rollout budget grows from 7k to 15k, whereas Qwen reaches its highest score at 10k rollouts (62.67), followed by a decrease at 15k rollouts (60.0). Overall, these results suggest that generating proposals that pass minibatch evaluation is challenging, and that passing both minibatch and validation evaluations does not necessarily result in a new best-performing candidate. Together with the mutation usage analysis, the results suggest that effectively exploiting historical mutation experience involves not only reusing relevant MEUs but also producing changes that improve performance beyond the selected parent and, ultimately, the best candidate found so far.



\begin{table}[t]
\centering
\caption{Proposal outcomes and test performance under different rollout budgets on HotpotQA.}
\label{tab:success_failure_reuse}
\small
\resizebox{\columnwidth}{!}{%
\begin{tabular}{p{3.2cm}cccccc}
\toprule
& \multicolumn{3}{c}{Qwen3-8B} & \multicolumn{3}{c}{Mistral3.2-24B} \\
\cmidrule(lr){2-4} \cmidrule(lr){5-7}
& 7k & 10k & 15k & 7k & 10k & 15k \\
\midrule
Overpass Best Score
& 6 (5.7\%) & 6 (4.0\%) & 5 (1.6\%)
& 5 (6.8\%) & 8 (6.8\%) & 11 (5.5\%) \\

Pass Minibatch, Pass Val.
& 12 (11.4\%) & 16 (10.7\%) & 13 (4.2\%)
& 10 (13.5\%) & 17 (14.5\%) & 25 (12.4\%) \\

Pass Minibatch, Fail Val.
& 8 (7.6\%) & 14 (9.4\%) & 30 (9.6\%)
& 11 (14.9\%) & 13 (11.1\%) & 20 (9.9\%) \\

Fail Minibatch
& 85 (80.9\%) & 119 (79.9\%) & 270 (86.3\%)
& 53 (71.6\%) & 87 (74.4\%) & 157 (77.7\%) \\
\midrule
Total Proposals
& 105 & 149 & 313 & 74 & 117 & 202 \\
\midrule
Test Score
& 59.67 & 62.67 & 60.0 & 59.33 & 63.0 & 66.0 \\
\bottomrule
\end{tabular}
}
\end{table}

\section{Conclusion}

We introduced \memgepa{}, an extension of GEPA that incorporates persistent memory of mutation experiences to inform subsequent optimization iterations. Our experimental results demonstrate the potential benefits of this approach across benchmark tasks and an interactive agent optimization setting. On the benchmark suite, \memgepa{} achieves higher test scores than GEPA in several settings, although improvements are not uniform across models and tasks, highlighting the model-dependent nature of leveraging historical mutation experience. In the interactive agent optimization experiment using NVIDIA NeMo Gym, \memgepa{} also achieves higher mean validation performance than GEPA and the random-retrieval variant. Overall, these findings suggest that retaining mutation experience alone is not sufficient; retrieving and effectively exploiting relevant historical experiences is also important. \memgepa{} provides a foundation for experience-driven prompt and agent optimization, while motivating further investigation into when and how models can benefit from accumulated optimization experience.

\bibliographystyle{plain}
\bibliography{references}

\end{document}